\documentclass[10pt,twocolumn,letterpaper]{article}

\usepackage{cvpr}              

\usepackage{amsfonts}
\usepackage{amsthm}
\usepackage{mathrsfs}
\usepackage{multirow}
\usepackage{makecell}
\usepackage{threeparttable}
\usepackage{adjustbox}

\usepackage{algorithm}
\usepackage{algorithmic}
\usepackage[table]{xcolor}
\usepackage{textcomp}
\usepackage{graphicx}

\definecolor{cvprblue}{rgb}{0.21,0.49,0.74}
\usepackage[pagebackref,breaklinks,colorlinks,allcolors=cvprblue]{hyperref}

\def\confName{CVPR}
\def\confYear{2027}
\definecolor{ourslight}{HTML}{E7F6EC}
\definecolor{oursblue}{HTML}{0072B2}
\newcommand{\fdr}{\mathrm{FD}^{6}_{r}}

\newcommand{\ditdh}{DiT$^{\text{DH}}$-XL}
\title{DuoRAE: Bridging Semantics and Reconstruction for Image Generation}

\author{
Shawn Chen\textsuperscript{\thanks{Equal contribution.}}, 
Wyhao Gao\textsuperscript{*}, 
Jasper Sham\textsuperscript{*}, 
Mingzhe Zheng, 
Dongyang Jin \\ 
Chuanfu Shen, 
Ryan Xu
\thanks{Corresponding author.}
}

\begin{document}
\maketitle

\begin{abstract}
Representation autoencoders (RAEs) train generators in the feature space of frozen pretrained encoders, but semantic features may not retain the fine-grained details needed for faithful reconstruction. Most prior methods draw these details from intermediate layers of the same encoder, whose pretraining objective does not involve pixel reconstruction. We introduce DuoRAE, which supplements frozen DINOv3 features with features from a frozen MAE encoder pretrained to reconstruct masked pixels. To address the generation degradation caused by directly fusing MAE features, Residual-Capped Fusion (RCF) retrieves them through cross-attention and bounds the resulting update relative to the DINOv3 features, and Relation Matching (RM) aligns the fused latent with their coarse spatial relations. The fused latent keeps the shape of the DINOv3 features, so the generator architecture is unchanged. On ImageNet-256, DuoRAE reduces rFID from 0.299 to 0.168 relative to RAEv2 and improves guided gFID from 1.060 to 1.012. For text-to-image generation, it improves GenEval, DPG-Bench, and GenAI-Bench over RAEv2 before and after supervised fine-tuning, raising post-fine-tuning GenEval from 84.86 to 88.68. 
\end{abstract}

\begin{figure}[!t]
    \centering
    \includegraphics[width=\linewidth]{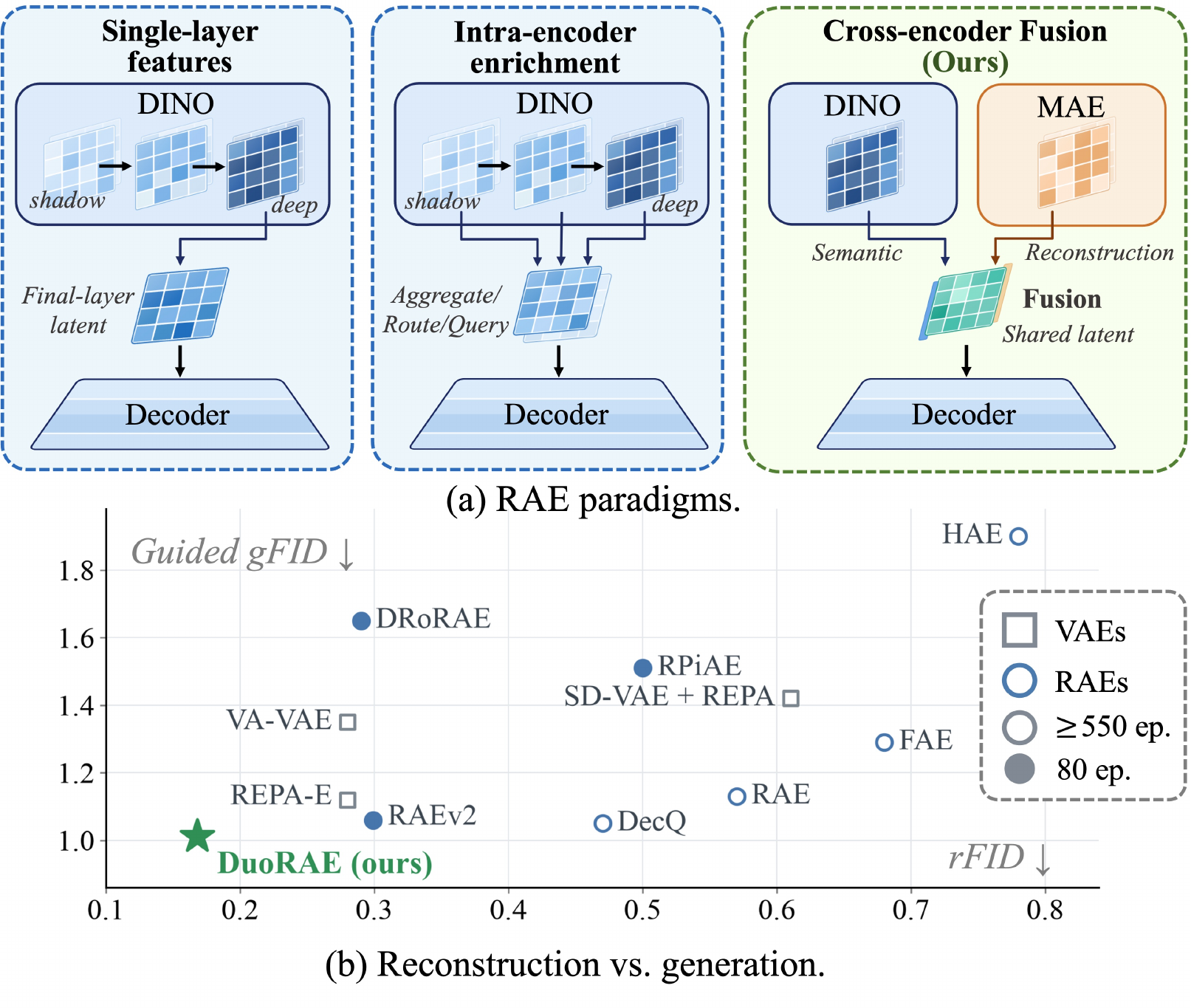}
    \caption{\textbf{Representation autoencoding paradigms.} (a) Prior RAEs decode features from a single DINO layer or enrich them within the same encoder, while DuoRAE fuses features from DINO and MAE. (b) rFID and guided gFID on ImageNet-256.}
    \vspace{-4mm}
    \label{fig:intro}
\end{figure}

\section{Introduction}
\label{sec:introduction}

Latent generative models learn image distributions in the compact latent space of an autoencoder~\cite{esser2021vqgan,rombach2022ldm,peebles2023dit}. These latents are typically learned for reconstruction, whereas self-supervised encoders such as DINOv2 and DINOv3 learn transferable global and dense semantic features~\cite{oquab2024dinov2,simeoni2025dinov3}, and aligning generators with such features improves generative training~\cite{yu2025repa}. Representation Autoencoders (RAEs) go further by training the generator directly in the feature space of a frozen pretrained encoder, with only a decoder learned for reconstruction~\cite{zheng2025rae}. However, semantic features may not retain the colors, textures, and local structures needed for faithful reconstruction. Recovering these details without losing the semantic structure that makes these features effective for generation is therefore a central problem for RAEs.

Most recent RAEs recover these details from intermediate layers of the same encoder. RAEv2 averages a fixed set of layers~\cite{singh2026raev2}, DRoRAE learns cross-layer fusion but trains the fusion module before adapting the decoder~\cite{zhu2026drorae}, and DecQ condenses intermediate features into additional query tokens that the generator must also model~\cite{wang2026decq}. Because these layers are trained with the same self-supervised objective, which does not require pixel reconstruction, they can supply only the details that this objective retains. LV-RAE instead trains a separate lightweight encoder to learn the missing low-level information and adds its output to frozen DINOv3 features~\cite{liu2026lvrae}, but its generation still trails RAE with the same generator and training length (Table~\ref{tab:guided}). Existing methods thus either draw detail from a single semantic encoder or learn it during tokenizer training. 

MAE offers a different source of detail, as it is pretrained to reconstruct masked pixels~\cite{he2021mae}. In the encoder comparison of RAE, MAE yields the best reconstruction but substantially worse generation~\cite{zheng2025rae}, suggesting that its features are better used to supplement a semantic latent than to replace it. However, we find that simply fusing MAE features into DINOv3 through cross-attention improves reconstruction but degrades generation relative to DINOv3 alone (Section~\ref{sec:ablations}). We therefore ask: \emph{how can a tokenizer exploit the reconstruction information of MAE while keeping its latent space suitable for generation?}

We propose \textbf{DuoRAE}, which constrains how MAE features may change the frozen DINOv3 features (Figure~\ref{fig:intro}(a)). \textbf{Residual-Capped Fusion (RCF)} bounds the size of the MAE-induced update relative to the DINOv3 features, and \textbf{Relation Matching (RM)} encourages the fused latent to keep their coarse spatial relations. The fused latent keeps the token count and channel dimension of the DINOv3 features, so the generator architecture is unchanged. 

RCF uses the DINOv3 features as queries and the MAE features as keys and values, so each DINOv3 token can retrieve MAE information from the entire image. Following the residual fusion of DRoRAE~\cite{zhu2026drorae}, the retrieved information is added to the DINOv3 features as a residual, which RCF rescales per image so that its magnitude stays within a fixed fraction of theirs. A bounded update can still change which regions resemble each other. Inspired by relational distillation~\cite{park2019rkd,tung2019spkd}, RM therefore matches the similarities between pooled regions of the fused latent to those of the DINOv3 features, without requiring token-wise feature matching. RCF and the decoder are trained jointly in a single stage with reconstruction losses and RM.

On ImageNet-256, DuoRAE achieves the best reconstruction among the compared tokenizers on all four metrics, reducing rFID from 0.299 to 0.168 relative to RAEv2. With the same generator, training epochs, and guidance as RAEv2, it also lowers guided gFID from 1.060 to 1.012 (Figure~\ref{fig:intro}(b)). For text-to-image generation, DuoRAE improves GenEval, DPG-Bench, and GenAI-Bench over RAEv2 both before and after supervised fine-tuning. Our main contributions are as follows:

\begin{itemize} 
\item We propose \textbf{DuoRAE}, which fuses MAE features into frozen DINOv3 features with \textbf{RCF}, bounding the MAE-induced update relative to the DINOv3 features, and \textbf{RM}, aligning the fused latent with their coarse spatial relations. DuoRAE keeps the latent shape and generator architecture unchanged and trains fusion and decoding jointly in a single stage.
\item On ImageNet-256, DuoRAE achieves the best reconstruction and guided gFID among the compared methods, and improves all three text-to-image benchmarks over RAEv2 before and after supervised fine-tuning. 
\item Our analysis shows that the reconstruction gain comes from the MAE features. Without the residual cap, the MAE-induced update grows several times larger than the DINOv3 features and degrades generation, while RCF and RM together reduce gFID by 49\% relative to unconstrained cross-attention. 
\end{itemize} 

\section{Related Work}
\paragraph{Pretrained representations for latent generation.}
Latent diffusion models learn image distributions in the compact latent spaces of reconstruction-trained autoencoders~\citep{rombach2022ldm,peebles2023dit,wu2025hunyuanvideo}. To bring pretrained visual knowledge into this pipeline, REPA aligns intermediate diffusion features with a pretrained encoder~\citep{yu2025repa}, VA-VAE aligns the tokenizer latent with a vision foundation model~\citep{yao2025vavae}, and REPA-E uses this alignment to tune the VAE and the diffusion model end to end~\citep{leng2025repae}. RAE trains the generator directly in the feature space of a frozen pretrained encoder with a learned decoder, and compares encoders including DINOv2, SigLIP2, and MAE~\citep{zheng2025rae}. FAE compresses pretrained features into a low-dimensional latent~\citep{gao2025fae}, and HAE models the latent on a hypersphere~\citep{chang2026hae}. Each of these approaches draws on a single pretrained encoder. DuoRAE combines two frozen encoders, DINOv3 and MAE, which are pretrained with self-distillation and masked pixel reconstruction, respectively~\citep{simeoni2025dinov3,he2021mae}.

\paragraph{Detail enrichment and representation fusion.}
Recent tokenizers enrich final-layer semantic features with additional detail~\cite{eventgait,eventgaitsupp,jin2025denoising,chen2026beyond}. RAEv2 averages a fixed set of encoder layers, so the layers are selected in advance and their combination does not depend on the input~\citep{singh2026raev2}. DRoRAE learns routed residual fusion across all encoder layers and trains the fusion module before adapting the decoder~\citep{zhu2026drorae}. HiRAE adds depth-dependent residual budgets to learned full-depth fusion and trains it jointly with the decoder~\citep{zhu2026hirae}. DecQ condenses intermediate features into additional query tokens that the generator models together with the patch tokens~\citep{wang2026decq}, and IDEAL aligns discrete tokens with both shallow and deep features of a vision foundation model~\citep{chen2026ideal}. These methods exploit complementary depths within one pretrained encoder. LV-RAE instead trains a lightweight encoder that adds low-level information to frozen DINOv3 features through a zero-initialized residual~\citep{liu2026lvrae}. DuoRAE draws the additional detail from a second frozen encoder pretrained with a different objective, and fuses it through input-dependent cross-attention trained jointly with the decoder.

\begin{figure*}[tb]
    \centering
    \includegraphics[width=\linewidth]{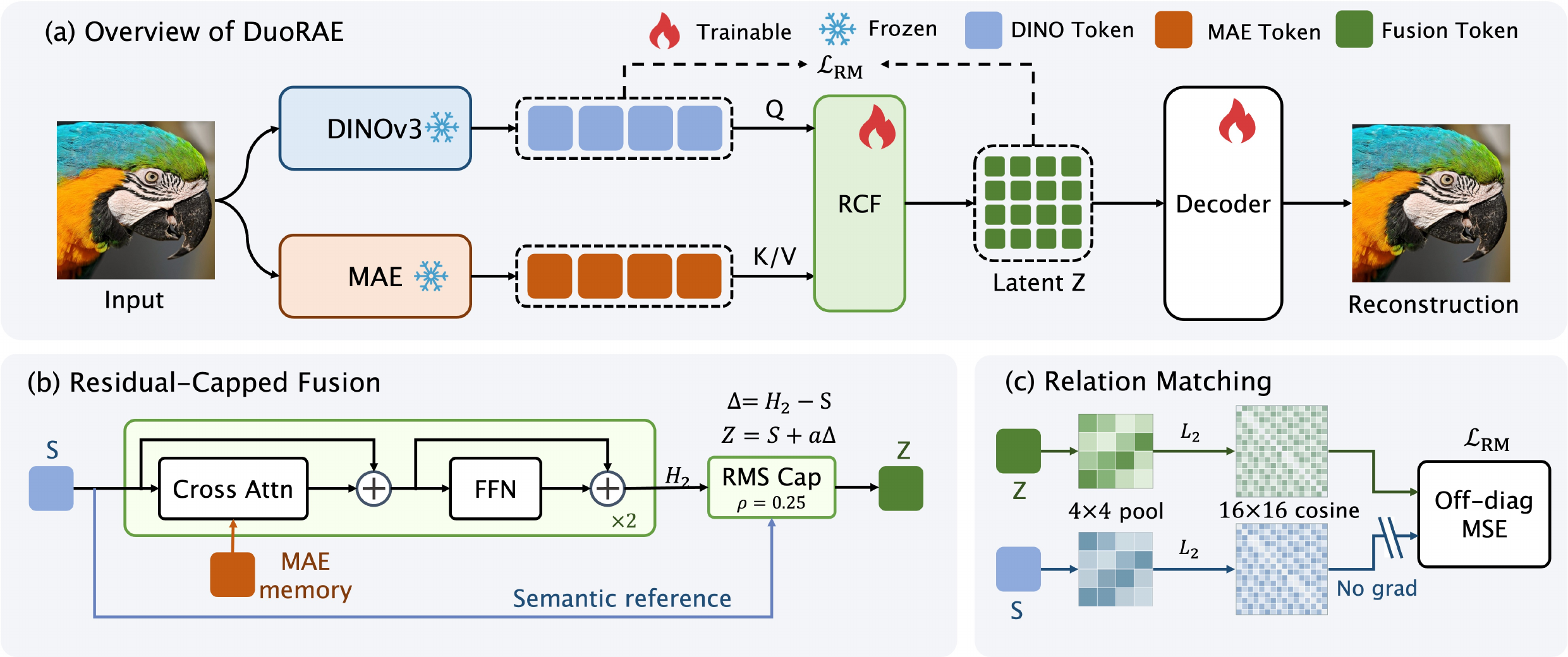}
    \caption{\textbf{Overview of DuoRAE.} (a) RCF fuses frozen DINOv3 and MAE features into the latent $\mathbf{Z}$, which a trainable decoder maps to pixels. (b) RCF updates the DINOv3 features through two cross-attention blocks over the MAE memory and caps the aggregate residual. (c) RM matches the coarse spatial relations of $\mathbf{Z}$ to those of $\mathbf{S}$.}
    \vspace{-4mm}
    \label{fig:overview}
\end{figure*}

\paragraph{Representation constraints and relation preservation.}
Better reconstruction does not necessarily lead to better generation~\citep{yao2025vavae,jin2026semantic,xu2026scalar++,gao2026pari}, and \citet{zhong2026diffusability} systematically study how latent properties relate to generation quality. LV-RAE observes that information-rich latents make the decoder sensitive to perturbations of generated latents, and addresses this with decoder fine-tuning and latent noise~\citep{liu2026lvrae}. RPiAE fine-tunes a representation-initialized encoder for reconstruction while regularizing it toward the pretrained representation space~\citep{gong2026rpiae}. These results suggest that detail enrichment should also control how much the representation changes. Relational and similarity-preserving knowledge distillation transfer relations among samples, supervising structure without matching individual features~\citep{park2019rkd,tung2019spkd}, and the Gram anchoring of DINOv3 regularizes similarities among patch features during pretraining~\citep{simeoni2025dinov3}. RM applies this relational view to fusion: it supervises the fused latent with the coarse region similarities of the DINOv3 features, complementing the magnitude bound of RCF.

\section{Method}
\label{sec:method}

\subsection{Preliminaries}
\label{sec:preliminaries}

RAE~\citep{zheng2025rae} uses a frozen pretrained encoder $E$ as the tokenizer. For a $256\times256$ image $\mathbf{x}$, $E$ produces $N=256$ patch tokens of width $C$, $\mathbf{z}=E(\mathbf{x})\in\mathbb{R}^{N\times C}$, and a ViT decoder $D$ is trained to map $\mathbf{z}$ back to pixels with L1, LPIPS~\citep{zhang2018lpips}, and adversarial~\citep{goodfellow2014gan} losses. Because generated latents follow a continuous distribution, the decoder is trained on latents perturbed by Gaussian noise of random strength. A diffusion transformer $v_{\psi}$ is then trained in this latent space with flow matching~\citep{lipman2023flow,liu2023rectified}:
\begin{equation}
\begin{aligned}
\mathcal{L}_{\mathrm{FM}} &= \mathbb{E}_{\mathbf{z},\mathbf{n},t}\big\|v_{\psi}(\mathbf{z}_t,t,y)-(\mathbf{n}-\mathbf{z})\big\|_2^2,\\
\mathbf{z}_t &= (1-t)\mathbf{z}+t\mathbf{n},
\end{aligned}
\label{eq:flow_matching}
\end{equation}
where $\mathbf{n}\sim\mathcal{N}(\mathbf{0},\mathbf{I})$, $t\in[0,1]$, and $y$ is the class or text condition.

RAEv2~\citep{singh2026raev2} keeps this pipeline with DINOv3-L as the encoder and adds REPA~\citep{yu2025repa} to generator training. It aggregates patch features from several encoder layers without trainable parameters, which keeps the $N\times C$ latent shape and improves reconstruction over the final layer alone. These features still come from a single encoder whose pretraining objective does not involve pixel reconstruction. DuoRAE keeps the decoder, noise augmentation, and generator recipe of this pipeline, and changes only how the latent is formed.

\subsection{Overview}
\label{sec:overview}
DuoRAE forms the latent from two frozen encoders (Figure~\ref{fig:overview}): DINOv3 provides the semantic representation, and MAE supplies reconstruction-oriented detail. Residual-Capped Fusion (RCF) retrieves MAE information through cross-attention and bounds the resulting update, and Relation Matching (RM) supervises the coarse spatial relations of the fused latent during tokenizer training. Only RCF and the decoder are trained.

For an input image $\mathbf{x}$, the noise-free pipeline is
\begin{equation}
\begin{aligned}
\mathbf{S} &= E_{\mathrm{DINO}}(\mathbf{x}),\qquad
\mathbf{M} = E_{\mathrm{MAE}}(\mathbf{x}),\\
\mathbf{Z} &= F_{\theta}(\mathbf{S},\mathbf{M}),\qquad
\widehat{\mathbf{x}} = D_{\phi}(\mathbf{Z}),
\end{aligned}
\label{eq:duorae_pipeline}
\end{equation}
where $E_{\mathrm{DINO}}$ includes the fixed DINOv3 layer aggregation, $E_{\mathrm{MAE}}$ extracts MAE features, $F_{\theta}$ is RCF, and $D_{\phi}$ is the decoder. The latent $\mathbf{Z}$ has the same $N\times C$ shape as $\mathbf{S}$.

\subsection{Frozen dual-encoder representations}
\label{sec:dual_encoders}

We use DINOv3-L/16~\citep{simeoni2025dinov3} and MAE-B/16~\citep{he2021mae}, whose feature widths are $C=1024$ and $C_{\mathrm{M}}=768$. Both encoders produce a $16\times16$ patch grid in the same spatial order, giving $\mathbf{S}\in\mathbb{R}^{N\times C}$ and $\mathbf{M}\in\mathbb{R}^{N\times C_{\mathrm{M}}}$.

\noindent \textbf{DINOv3 semantic features.}
We adopt the K7 aggregation of the released RAEv2 implementation~\citep{singh2026raev2}. Let $\mathbf{P}^{(k)}\in\mathbb{R}^{N\times C}$ denote the normalized patch features of transformer layer $k$, excluding class and register tokens. With zero-based layer indices $\mathcal{K}=\{11,13,15,17,19,21,23\}$, the feature at patch $i$ is
\begin{equation}
\mathbf{S}_i = \frac{1}{7}\sum_{k\in\mathcal{K}}\mathbf{P}^{(k)}_i
+ \frac{1}{N}\sum_{j=1}^{N}\mathbf{P}^{(23)}_j.
\label{eq:duorae_semantic_features}
\end{equation}
The first term averages the selected layers at each position, and the second term broadcasts the spatial mean of the final layer to every position as image-level context. The aggregation has no trainable parameters.

\noindent \textbf{MAE reconstruction features.}
We use the final-layer patch features of the MAE encoder as the memory $\mathbf{M}$. Masking is disabled, so all $N$ patches are kept in their original order, and the class token is discarded. The MAE pixel decoder is not used.

\subsection{Residual-Capped Fusion}
\label{sec:rcf}

RCF uses the DINOv3 features as the query stream and the MAE features as a fixed memory. It therefore keeps one output token per DINOv3 patch, while each token can retrieve information from the entire MAE grid. The module consists of two cross-attention blocks followed by a cap on their aggregate residual.

\noindent \textbf{Cross-encoder attention.}
Starting from $\mathbf{H}_0=\mathbf{S}$, block $b\in\{1,2\}$ computes
\begin{equation}
\begin{aligned}
\mathbf{Q}_{b} &= \mathcal{R}\big(\operatorname{LN}(\mathbf{H}_{b-1})\mathbf{W}^{Q}_{b}\big),\\
\mathbf{K}_{b} &= \mathcal{R}\big(\operatorname{LN}(\mathbf{M})\mathbf{W}^{K}_{b}\big),\quad
\mathbf{V}_{b} = \operatorname{LN}(\mathbf{M})\mathbf{W}^{V}_{b},\\
\mathbf{U}_{b} &= \mathbf{H}_{b-1}+\operatorname{MHA}(\mathbf{Q}_{b},\mathbf{K}_{b},\mathbf{V}_{b})\,\mathbf{W}^{O}_{b},\\
\mathbf{H}_{b} &= \mathbf{U}_{b}+\operatorname{FFN}_{b}\big(\operatorname{LN}(\mathbf{U}_{b})\big),
\end{aligned}
\label{eq:rcf_block}
\end{equation}
where each LN has its own parameters and biases are omitted. $\mathbf{W}^{K}_{b}$ and $\mathbf{W}^{V}_{b}$ map the $C_{\mathrm{M}}$-dimensional MAE features to $C$ channels. MHA is 16-head softmax attention over all $N$ memory tokens, and $\operatorname{FFN}_{b}$ is a two-layer MLP with hidden width $4C$ and GELU. $\mathcal{R}$ applies two-dimensional rotary positional embeddings to queries and keys on the shared $16\times16$ grid, so attention scores depend on the relative displacement between DINOv3 and MAE patches without restricting retrieval to the same location. The second block queries the updated stream and can thus build on the information retrieved by the first. We zero-initialize the output projections of the attention and the FFN, so each block starts as the identity and training begins from $\mathbf{Z}=\mathbf{S}$.

\noindent \textbf{Bounding the aggregate residual.}
Reconstruction supervision alone does not limit how far the update moves the latent away from the DINOv3 features. Without a bound, the update grows several times larger than $\mathbf{S}$, and generation becomes worse than with DINOv3 features alone (Section~\ref{sec:ablations}). RCF therefore bounds the update relative to the magnitude of $\mathbf{S}$. Let $\boldsymbol{\Delta}=\mathbf{H}_2-\mathbf{S}$ be the complete update of both blocks, and let $r(\mathbf{X})=\|\mathbf{X}\|_{F}/\sqrt{NC}$ denote the root-mean-square magnitude. RCF outputs
\begin{equation}
\begin{aligned}
a &= \min\!\left(1,\frac{\rho\,r(\mathbf{S})}
{\max(r(\boldsymbol{\Delta}),\epsilon)}\right),\\
\mathbf{Z} &= \mathbf{S}+a\boldsymbol{\Delta},
\end{aligned}
\label{eq:rcf_cap}
\end{equation}
with $\rho=0.25$ and $\epsilon=10^{-6}$, where $a$ is computed for each image over all tokens and channels. This guarantees
\begin{equation}
r(\mathbf{Z}-\mathbf{S})\leq\rho\,r(\mathbf{S}).
\label{eq:rcf_bound}
\end{equation}
The allowed update scales with the magnitude of the semantic features. A single scalar $a\leq1$ shrinks the update without changing its direction or its relative allocation across tokens and channels. Because the cap acts on the final residual, the bound constrains only the latent passed to the decoder, and the intermediate states of the two blocks are left unconstrained.

\subsection{Relation Matching}
\label{sec:rm}

The cap limits the magnitude of the update but not its effect on regional similarities, since two updates with the same RMS magnitude can produce different spatial relation patterns. RM therefore matches the relations between coarse regions of the fused latent $\mathbf{Z}$ to those of the DINOv3 features $\mathbf{S}$. 

\begin{table*}[t]
\centering
\caption{\textbf{ImageNet-256 reconstruction.} Trainable parameters are reported only for frozen-backbone methods, excluding decoders. \textbf{Bold} and \underline{underlined} values indicate the best and second-best results. Rows highlighted with \colorbox{ourslight}{\phantom{xx}} denote our method. }
\label{tab:reconstruction}
\small
\setlength{\tabcolsep}{5pt}
\begin{adjustbox}{max width=\textwidth}
\begin{tabular}{lllcrcccc}
\toprule
Family & Tokenizer & Encoder & Frozen & Trainable (M) & rFID $\downarrow$ & PSNR $\uparrow$ & SSIM $\uparrow$ & LPIPS $\downarrow$\\
\midrule
 & SD-VAE~\citep{rombach2022ldm} & Conv., trained & $\times$ & -- & 0.610 & 26.90 & 0.736 & 0.130\\
 & VA-VAE~\citep{yao2025vavae} & Conv., trained & $\times$ & -- & \underline{0.280} & \underline{27.96} & \underline{0.790} & {0.096}\\
\multirow{-3}{*}{VAE} & REPA-E~\citep{leng2025repae} & Conv., E2E-tuned & $\times$ & -- & \underline{0.280} & 26.25 & 0.750 & 0.110\\
\midrule
 & RPiAE~\citep{gong2026rpiae} & DINOv2-B, fine-tuned & $\times$ & -- & 0.500 & 21.30 & 0.525 & 0.216\\
 & FAE~\citep{gao2025fae} & DINOv2-g & \checkmark & 38.2 & 0.680 & -- & -- & --\\
 & HAE~\citep{chang2026hae} & DINOv3-L + stem & \checkmark & $\sim$ 2.7 & 0.780 & 25.20 & -- & --\\
 & RAE~\citep{zheng2025rae} & DINOv2-B & \checkmark & 0 & 0.570 & 18.80 & 0.483 & 0.256\\
 & DRoRAE~\citep{zhu2026drorae} & DINOv2-B & \checkmark & $\sim$ 29.0 & 0.290 & 24.32 & 0.701 & 0.134\\
 & DecQ~\citep{wang2026decq} & DINOv2-B & \checkmark & 29.3 & 0.470 & 22.76 & 0.630 & --\\
 & RAEv2~\citep{singh2026raev2} & DINOv3-L & \checkmark & 0 & 0.299 & 22.58 & 0.626 & \underline{0.074}\\
\rowcolor{ourslight}\cellcolor{white}\multirow{-8}{*}{RAE} & DuoRAE  & DINOv3-L + MAE-B & \checkmark & 24.1 & \textbf{0.168} & \textbf{28.24} & \textbf{0.837} & \textbf{0.032}\\
\bottomrule
\end{tabular}
\end{adjustbox}
\vspace{-2mm}
\end{table*}

\begin{figure*}[!t]
    \centering
    \includegraphics[width=0.9\linewidth]{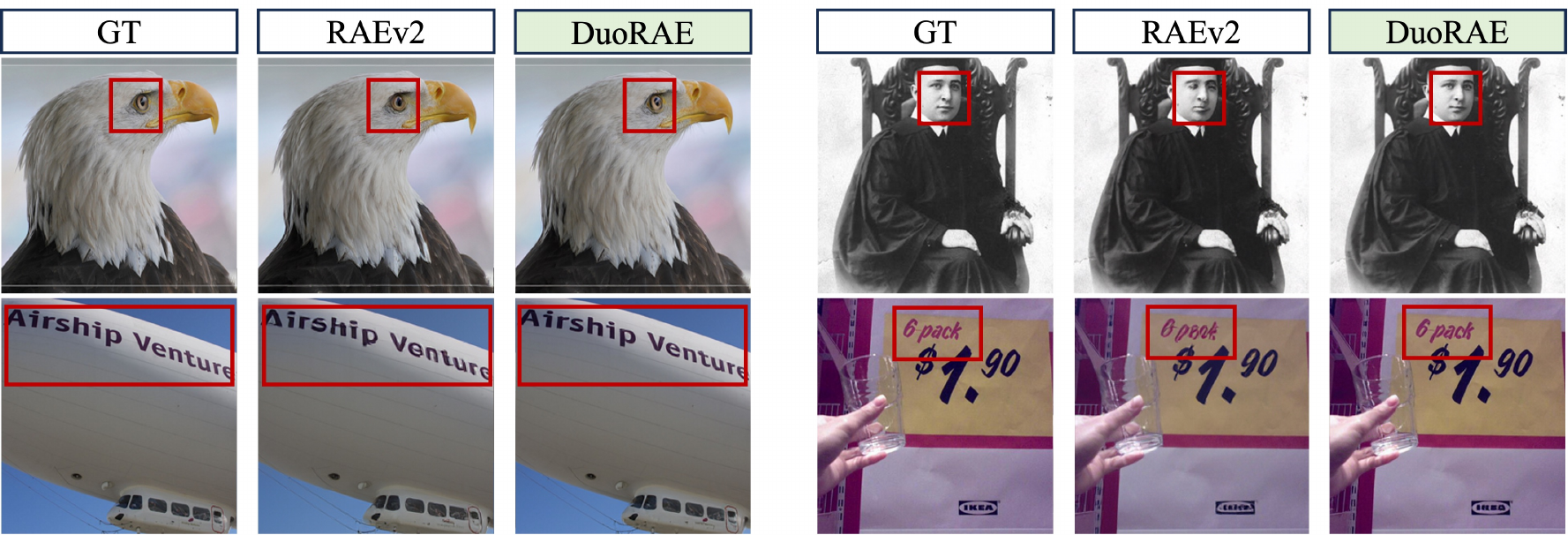}
    \caption{\textbf{Reconstruction comparison with RAEv2.} Red boxes highlight fine details.}
    \label{fig:rec}
    \vspace{-4mm}
\end{figure*}

For $\mathbf{X}\in\{\mathbf{S},\mathbf{Z}\}$, we average-pool the $16\times16$ token grid into a $4\times4$ grid of non-overlapping regions, giving $n=16$ regional features $\overline{\mathbf{X}}_i\in\mathbb{R}^{C}$. Their pairwise cosine similarities and the per-image loss are
\begin{equation}
\begin{aligned}
G_{ij}(\mathbf{X}) &= \frac{\langle\overline{\mathbf{X}}_i,\overline{\mathbf{X}}_j\rangle}{\|\overline{\mathbf{X}}_i\|_2\,\|\overline{\mathbf{X}}_j\|_2},\\
\ell_{\mathrm{RM}} &= \frac{1}{n(n-1)}\sum_{i\ne j}\Big(G_{ij}(\mathbf{Z})-\operatorname{sg}\big(G_{ij}(\mathbf{S})\big)\Big)^{2},
\end{aligned}
\label{eq:rm_loss}
\end{equation}
where $\operatorname{sg}$ denotes stop-gradient, and $\mathcal{L}_{\mathrm{RM}}$ averages $\ell_{\mathrm{RM}}$ over the minibatch. Self-similarities are excluded because they carry no relation between distinct regions. Cosine similarity ignores feature magnitude, so RM constrains the relational structure while the cap regulates the magnitude. Because RM operates on pooled regions, it leaves freedom for adjustments within each region, and the reconstruction objective determines which adjustments help recover the image.

\subsection{Tokenizer training}
\label{sec:tokenizer_training}

\noindent \textbf{Latent noise and objective.}
During training, the decoder receives a perturbed copy of the clean latent:
\begin{equation}
\begin{aligned}
\widetilde{\mathbf{Z}} &= \mathbf{Z}+\sigma u\boldsymbol{\xi},\\
u &\sim\mathcal{U}(0,1),\qquad
\boldsymbol{\xi}\sim\mathcal{N}(\mathbf{0},\mathbf{I}),
\end{aligned}
\label{eq:duorae_latent_noise}
\end{equation}
where $\sigma=0.8$, $u$ is sampled for each image, and $\boldsymbol{\xi}$ is sampled independently for every entry. The decoder thus learns to reconstruct the image across a range of perturbation strengths. RM and the bound in Eq.~\eqref{eq:rcf_bound} are computed on the clean latent $\mathbf{Z}$, so both concern only the fusion update and exclude the sampled noise. The tokenizer objective is
\begin{equation}
\mathcal{L}_{\mathrm{tok}} = \mathcal{L}_{\mathrm{rec}}\big(D_{\phi}(\widetilde{\mathbf{Z}}),\mathbf{x}\big)
+ \lambda_{\mathrm{RM}}\mathcal{L}_{\mathrm{RM}},
\label{eq:duorae_training_loss}
\end{equation}
where $\mathcal{L}_{\mathrm{rec}}$ is the image reconstruction objective. Reconstruction gradients update both RCF and the decoder, whereas RM updates only RCF because it is computed before decoding with a detached target.

\noindent \textbf{Relation-loss weighting.}
We train RCF and the decoder with reconstruction losses only for two epochs (5,004 updates). We then calibrate $\lambda_{\mathrm{RM}}$ once, enable RM, and hold the coefficient fixed thereafter. Let $g_{\mathrm{rec}}$ and $g_{\mathrm{RM}}$ denote the reconstruction and RM gradient norms with respect to the clean latent on the calibration batch. We set
\begin{equation}
\lambda_{\mathrm{RM}}=\min\!\left(
\lambda_{\max},\,\eta\frac{g_{\mathrm{rec}}}{g_{\mathrm{RM}}}\right),
\label{eq:rm_weight}
\end{equation}
where $\eta=0.1$ is the target gradient ratio and $\lambda_{\max}=10^{4}$ caps the coefficient. The ratio therefore holds at calibration and can change as RCF and the decoder are optimized.

\noindent \textbf{Inference.}
At inference, the decoder receives the clean latent $\mathbf{Z}$, and this $16\times16\times1024$ latent is the space in which generators are trained. Generated latents are decoded directly by $D_{\phi}$ without running either encoder, and RM adds no inference cost.

\section{Experiments}

\begin{table*}[t]
\centering
\caption{\textbf{Guided ImageNet-256 generation.} \textbf{Bold} and \underline{underlined} values indicate the best and second-best results. Ep. denotes generator training epochs. CFG-int., AG, and IG denote interval CFG, AutoGuidance, and internal guidance, respectively. }
\label{tab:guided}
\small
\setlength{\tabcolsep}{4mm}
\begin{adjustbox}{max width=0.9\textwidth}
\begin{tabular}{lllrlccc}
\toprule
\multirow{2}{*}{Family} & \multicolumn{2}{c}{Model configuration} & \multicolumn{2}{c}{Training / guidance} & \multicolumn{3}{c}{Generation quality}\\
\cmidrule(lr){2-3}\cmidrule(lr){4-5}\cmidrule(lr){6-8}
 & Tokenizer / recipe & Generator & Ep. & Guide & gFID$\downarrow$ & IS$\uparrow$ & $\fdr\downarrow$\\
\midrule
 & SD-VAE & DiT-XL/2~\citep{peebles2023dit} & 1400 & CFG & 2.270 & 278.2 & --\\
 & SD-VAE & SiT-XL/2~\citep{ma2024sit} & 1400 & CFG & 2.060 & 270.3 & --\\
 & SD-VAE + REPA~\citep{yu2025repa} & SiT-XL/2 & 800 & CFG-int. & 1.420 & \textbf{305.7} & --\\
 & VA-VAE~\citep{yao2025vavae} & LightningDiT-XL & 800 & CFG & 1.350 & 295.3 & --\\
\multirow{-5}{*}{VAE} & REPA-E~\citep{leng2025repae} & SiT-XL/2 & 800 & CFG & 1.120 & \underline{302.9} & 3.040\\
\midrule
 & RPiAE~\citep{gong2026rpiae} & LightningDiT & 80 & AG & 1.510 & 225.9 & --\\
 & FAE~\citep{gao2025fae} & Modified SiT-XL & 800 & CFG & 1.290 & 268.0 & --\\
 & HAE~\citep{chang2026hae} & LightningDiT-XL/1 & 550 & CFG & 1.900 & 252.7 & --\\
 & RAE~\citep{zheng2025rae} & \ditdh & 800 & AG & 1.130 & 262.6 & 3.260\\
 & RAE~\citep{zheng2025rae} & \ditdh & 80 & AG & 1.740 & 235.0 & --\\
 & DRoRAE~\citep{zhu2026drorae} & \ditdh & 80 & AG & 1.650 & 230.6 & --\\
 & LV-RAE~\citep{liu2026lvrae} & \ditdh & 800 & AG & 1.820 & 249.7 & --\\
 & DecQ~\citep{wang2026decq} & \ditdh & 800 & AG & \underline{1.050} & 259.6 & --\\
 & RAEv2~\citep{singh2026raev2} & \ditdh & 80 & IG & 1.060 & 255.3 & \underline{2.170}\\
\rowcolor{ourslight}\cellcolor{white}\multirow{-10}{*}{RAE} & DuoRAE & \ditdh & 80 & IG & \textbf{1.012} & 256.8 & \textbf{1.923}\\
\bottomrule
\end{tabular}
\end{adjustbox}
\vspace{-4mm}
\end{table*}

\noindent \textbf{Datasets.}
ImageNet-1K~\citep{deng2009imagenet} at $256\times256$ resolution is used for both the tokenizer and the class-conditional generator. Both are trained on the training split, reconstruction is measured on all 50,000 validation images, and each generation result is computed from 50,000 samples under the ADM evaluation protocol~\citep{dhariwal2021diffusion}. For text-to-image (T2I) generation, the generator is pretrained on JourneyDB~\citep{sun2023journeydb} and the long- and short-caption subsets of BLIP3o~\citep{chen2025blip3o} at $256\times256$ as in RAEv2~\citep{singh2026raev2}, followed by supervised fine-tuning (SFT) on BLIP3o-60k. T2I models are evaluated on three prompt suites: GenEval~\citep{ghosh2023geneval} with 553 prompts on object-level composition such as counting, color, and spatial position; DPG-Bench~\citep{hu2024ella} with 1,065 dense prompts that describe multiple objects, attributes, and relations; and GenAI-Bench~\citep{li2024genaibench} with 1,600 compositional prompts that include counting, comparison, and negation.

\noindent \textbf{Training details.}
The tokenizer combines frozen DINOv3-L/16 and frozen MAE-B/16. RCF and a ViT-XL decoder are optimized jointly. On ImageNet, \ditdh{} is trained for 80 epochs as in RAEv2 and sampled with exponential moving average (EMA) weights. Guided results use internal guidance, and unguided results disable it while keeping class labels. For ablations, \ditdh{} is trained for 20 epochs and evaluated with internal guidance. T2I generators follow the RAEv2 recipe with 100K pretraining updates, and SFT starts from the pretrained weights. All models are trained on 16 NVIDIA A800 GPUs, and the appendix provides detailed configurations.

\noindent \textbf{Evaluation metrics.}
Reconstruction fidelity is measured by rFID, PSNR, SSIM, and LPIPS~\citep{zhang2018lpips}. Class-conditional generation is measured by gFID, IS, and $\fdr$~\citep{yang2026fdloss}, the arithmetic mean of normalized Fr{\'e}chet distances in six representation spaces: Inception, ConvNeXt, DINOv2, MAE, SigLIP, and CLIP. For T2I, we report the overall score of each benchmark on a 0--100 scale. GenEval verifies the generated objects with an object detector, DPG-Bench answers questions derived from each prompt with a VQA model, and GenAI-Bench computes VQAScore.

\subsection{Reconstruction quality}
\label{sec:reconstruction}

As shown in Table~\ref{tab:reconstruction}, DuoRAE achieves the best reconstruction on all four metrics among the compared tokenizers, including the VAEs with trained encoders. With the same frozen DINOv3-L encoder and $16\times16\times1024$ latent shape as RAEv2, DuoRAE reduces rFID from 0.299 to 0.168, a reduction of 43.8\%. Pixel-level fidelity also improves substantially: PSNR increases from 22.58 to 28.24~dB, SSIM increases from 0.626 to 0.837, and LPIPS decreases from 0.074 to 0.032. The PSNR of DuoRAE further exceeds that of VA-VAE (27.96~dB), the strongest VAE in the table. These gains suggest that MAE provides complementary information that improves reconstruction beyond the
DINOv3-only baseline. Figure~\ref{fig:rec} shows that DuoRAE better preserves fine details such as facial features and text strokes.

\begin{figure}[h]
    \centering
    \includegraphics[width=0.9\linewidth]{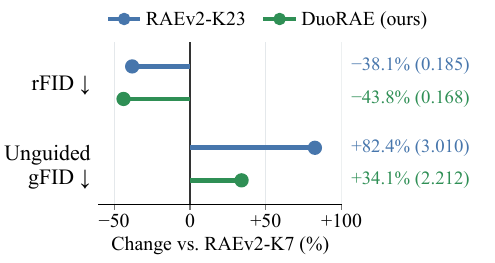}
    \caption{\textbf{Unguided ImageNet-256 generation.} Relative change in rFID and unguided gFID with respect to RAEv2-K7. }
    \label{fig:unguided}
    \vspace{-4mm}
\end{figure}

\begin{table*}[tb]
\centering
\caption{\textbf{Text-to-image evaluation of DuoRAE and baseline tokenizers.} Pre and SFT denote evaluation after pretraining and after supervised fine-tuning on BLIP3o-60k. \textbf{Bold} and \underline{underlined} values indicate the best and second-best results.}
\label{tab:text_to_image}
\small
\setlength{\tabcolsep}{5mm}
\begin{adjustbox}{max width=\textwidth}
\begin{tabular}{cccccccc}
\toprule
\multirow{2}{*}{Family} & \multirow{2}{*}{Tokenizer} & \multicolumn{2}{c}{GenEval $\uparrow$} & \multicolumn{2}{c}{DPG $\uparrow$} & \multicolumn{2}{c}{GenAI $\uparrow$}\\
\cmidrule(lr){3-4}\cmidrule(lr){5-6}\cmidrule(lr){7-8}
 &  & Pre & SFT & Pre & SFT & Pre & SFT\\
\midrule
VAE & FLUX-VAE~\citep{labs2024flux} & 49.73 & 84.13 & 78.86 & 83.48 & 63.65 & 68.75\\
\midrule
& RAE~\citep{zheng2025rae} & \underline{58.40} & 81.50 & 80.10 & 80.60 & 63.20 & 67.20\\
 & RAEv2~\citep{singh2026raev2} & 56.42 & \underline{84.86} & \underline{81.22} & \underline{84.90} & \underline{67.02} & \underline{71.69}\\
\rowcolor{ourslight}\cellcolor{white}\multirow{-3}{*}{RAE} & DuoRAE  & \textbf{60.85} & \textbf{88.68} & \textbf{82.86} & \textbf{86.80} & \textbf{68.02} & \textbf{72.95}\\
\bottomrule
\end{tabular}
\end{adjustbox}
\end{table*}

\subsection{Class-conditional generation}
\label{sec:c2i}

\begin{figure*}[h]
\centering
\includegraphics[width=0.9\linewidth]{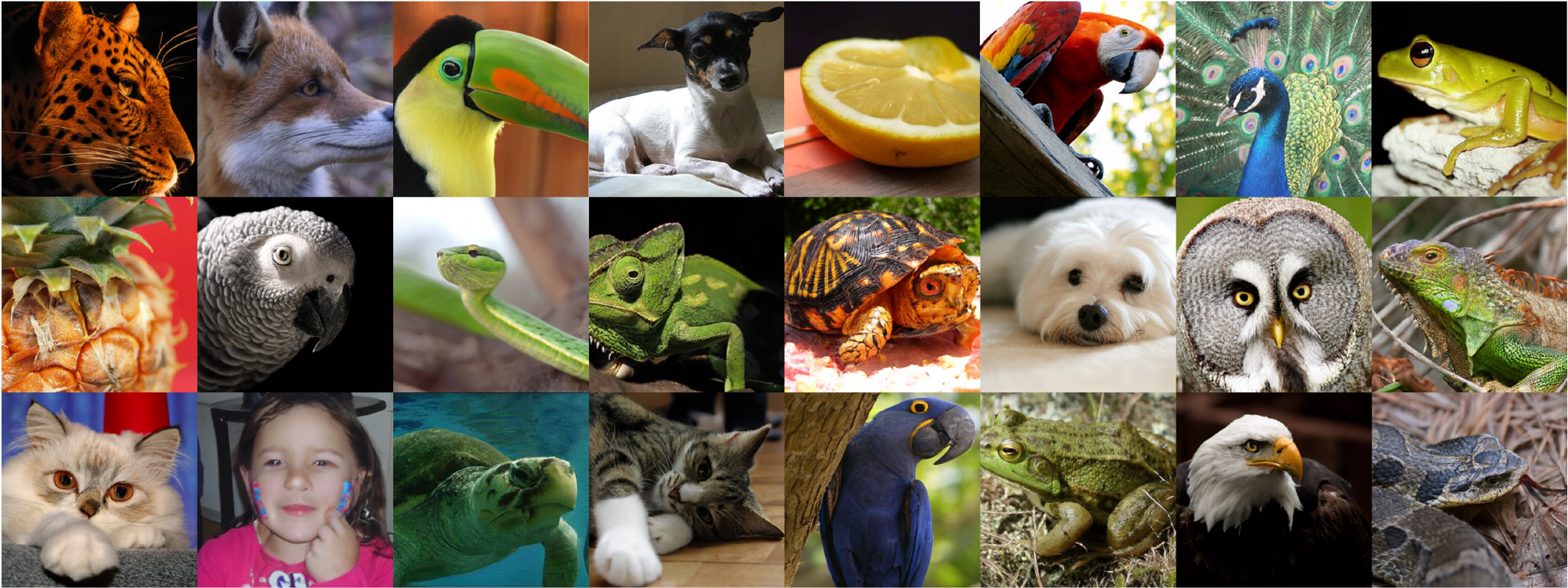}
\caption{\textbf{Class-conditional ImageNet-256 samples generated with DuoRAE.}}
\label{fig:c2i}
\vspace{-4mm}
\end{figure*}

\begin{figure}[tb]
\centering
\includegraphics[width=\linewidth]{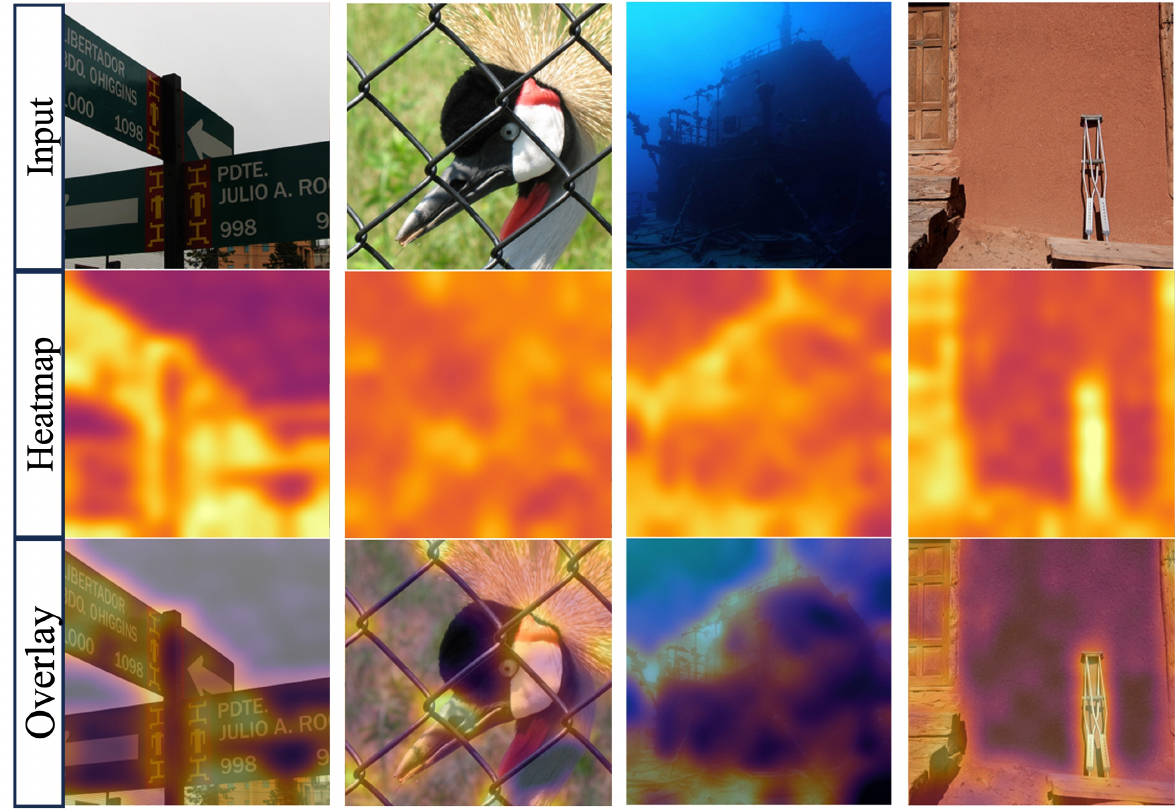}
\caption{\textbf{Per-token update of DuoRAE.} The capped update added to each DINOv3 token, upsampled from the $16\times16$ grid and smoothed. }
\label{fig:update_map}
\vspace{-6mm}
\end{figure}

As shown in Table~\ref{tab:guided}, DuoRAE achieves the lowest guided gFID and the lowest $\fdr$ among the compared methods. With the same \ditdh{} generator, 80 training epochs, and internal guidance as RAEv2, DuoRAE improves gFID from 1.060 to 1.012 and $\fdr$ from 2.170 to 1.923. 
DuoRAE improves the aggregate distance across six representation spaces. DuoRAE also outperforms DecQ (1.050) and RAE (1.130), whose generators are trained for 800 epochs, with one tenth of their generator training epochs. Its IS of 256.8 is comparable to that of RAEv2 (255.3), while VAE-based generators trained for 800 to 1400 epochs obtain higher IS. Figure~\ref{fig:c2i} shows samples generated with DuoRAE. 

Without guidance, DuoRAE remains behind RAEv2-K7 but outperforms RAEv2-K23 on both rFID and gFID (Figure~\ref{fig:unguided}). K7 and K23 aggregate 7 and 23 DINOv3 layers, respectively, and DuoRAE retains the K7 aggregation. Relative to K7, DuoRAE and K23 reduce rFID by 43.8\% and 38.1\%, respectively, while both increase unguided gFID.

\subsection{Text-to-image generation}
\label{sec:t2i}

As illustrated in Table~\ref{tab:text_to_image}, DuoRAE achieves the best score on all three benchmarks, both after pretraining and after SFT. Against RAEv2, which uses the same DINOv3-L encoder, the largest gain is on GenEval, where the score increases from 56.42 to 60.85 after pretraining and from 84.86 to 88.68 after SFT. DPG-Bench and GenAI-Bench improve by 1.64 and 1.00 points after pretraining and by 1.90 and 1.26 points after SFT, and thus the advantage remains after fine-tuning. FLUX-VAE and RAEv2 results are taken from HiRAE~\citep{zhu2026hirae}. RAE results are taken from RAEv2~\citep{singh2026raev2} and use a SigLIP2-B encoder with 150K pretraining updates. The appendix provides T2I samples generated with DuoRAE.

\subsection{Ablation studies}
\label{sec:ablations}

\begin{table*}[t]
\centering
\caption{\textbf{Component ablations of DuoRAE.} All variants fuse DINOv3-L and MAE-B. Generation uses internal guidance and 50K samples. Rows highlighted with \colorbox{ourslight}{\phantom{xx}} denote our setting.}
\label{tab:ablation_fusion}
\small
\setlength{\tabcolsep}{5pt}
\begin{adjustbox}{max width=\textwidth}
\begin{tabular}{clcccccccccc}
\toprule
\multirow{2}{*}{Index} & \multirow{2}{*}{Variant} & \multicolumn{2}{c}{RCF} & \multirow{2}{*}{RM} & \multicolumn{4}{c}{Reconstruction} & \multicolumn{3}{c}{Generation}\\
\cmidrule(lr){3-4}\cmidrule(lr){6-9}\cmidrule(lr){10-12}
 & & Cross-attn & Residual cap & & rFID $\downarrow$ & PSNR $\uparrow$ & SSIM $\uparrow$ & LPIPS $\downarrow$ & gFID $\downarrow$ & IS $\uparrow$ & $\fdr\downarrow$\\
\midrule
(a) & Linear + add & $\times$ & \checkmark & \checkmark & 0.203 & 26.48 & 0.780 & 0.042 & 2.342 & 241.78 & 3.604\\
(b) & w/o cap \& RM & \checkmark & $\times$ & $\times$ & 0.151 & 30.62 & 0.881 & 0.028 & 4.017 & 210.82 & 4.770\\
(c) & w/o cap & \checkmark & $\times$ & \checkmark & 0.162 & 29.03 & 0.856 & 0.030 & 2.721 & 234.60 & 3.772\\
(d) & w/o RM & \checkmark & \checkmark & $\times$ & 0.178 & 28.11 & 0.830 & 0.038 & 2.212 & 246.61 & 3.412\\
\rowcolor{ourslight}(e) & DuoRAE (full) & \checkmark & \checkmark & \checkmark & 0.168 & 28.24 & 0.837 & 0.032 & 2.039 & 250.37 & 2.866\\
\bottomrule
\end{tabular}
\end{adjustbox}
\vspace{-4mm}
\end{table*}

\begin{table}[h]
\centering
\caption{\textbf{Encoder complementarity.} All encoders are frozen, and DINOv3-L uses K7 aggregation. Paired inputs use identical fusion architectures. gFID uses internal guidance and 50K samples.}
\label{tab:ablation_encoders}
\small
\setlength{\tabcolsep}{3pt}
\begin{adjustbox}{max width=\columnwidth}
\begin{tabular}{lcccc}
\toprule
Encoder(s) & rFID $\downarrow$ & PSNR $\uparrow$ & LPIPS $\downarrow$ & gFID $\downarrow$\\
\midrule
DINOv3-L only & 0.299 & 22.58 & 0.153 & 2.369\\
MAE-B only & 0.204 & 27.93 & 0.036 & 2.751\\
DINOv3-L + DINOv3-L & 0.277 & 23.07 & 0.070 & 2.267\\
DINOv3-L + MAE-L & 0.174 & 27.94 & 0.033 & 2.034\\
\rowcolor{ourslight}DINOv3-L + MAE-B & 0.168 & 28.24 & 0.032 & 2.039\\
\bottomrule
\end{tabular}
\end{adjustbox}
\vspace{-4mm}
\end{table}

\noindent \textbf{Encoder combination.}
MAE features drive the reconstruction gain. Table~\ref{tab:ablation_encoders} separates the information source from the fusion capacity. Fusing DINOv3-L with a second copy of itself changes rFID only from 0.299 to 0.277 and PSNR from 22.58 to 23.07. Replacing the second input with MAE-L in the same fusion architecture reduces rFID to 0.174 and raises PSNR to 27.94. MAE-B alone reconstructs well but has the highest gFID (2.751), and the combination improves both rFID and gFID over either single encoder. MAE-B matches MAE-L (rFID 0.168 vs.\ 0.174; gFID 2.039 vs.\ 2.034), so DuoRAE uses the smaller MAE-B.

\noindent \textbf{Component ablations.}
Each component improves generation quality. In Table~\ref{tab:ablation_fusion}, replacing cross-attention with a linear projection of the MAE features added to the DINOv3 base (a) degrades both reconstruction (rFID 0.203 vs.\ 0.168) and generation (gFID 2.342 vs.\ 2.039). Cross-attention without the cap and RM (b) yields the best reconstruction among the variants, with rFID 0.151 and PSNR 30.62, but raises gFID to 4.017. Adding RM (c) or the cap (d) reduces gFID to 2.721 and 2.212, respectively, and combining both (e) gives the lowest gFID and $\fdr$ and the highest IS. The cap bounds the departure of the fused latent from the DINOv3 base, and with the cap in place, RM also improves reconstruction (rFID 0.178 vs.\ 0.168; LPIPS 0.038 vs.\ 0.032). From (b) to (e), rFID increases from 0.151 to 0.168 and PSNR decreases from 30.62 to 28.24, while gFID decreases by 49\% from 4.017 to 2.039.

\begin{figure}[t]
\centering
\includegraphics[width=\linewidth]{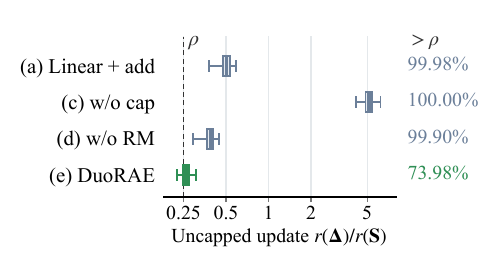}
\caption{\textbf{Uncapped update magnitude.} $r(\boldsymbol{\Delta})/r(\mathbf{S})$ before the cap on 5K ImageNet validation images. Right: fraction of images above $\rho$.}
\vspace{-4mm}
\label{fig:cap_update}
\end{figure}

\noindent \textbf{Update magnitude.}
Without the cap, the MAE-induced update is several times larger than the DINOv3 base. Figure~\ref{fig:cap_update} reports $r(\boldsymbol{\Delta})/r(\mathbf{S})$ before the cap. In variant (c), the median ratio is 5.14 and the ratio exceeds 3.5 on every image, even though RM is applied. For DuoRAE, the ratio has a median of 0.26 and ranges from 0.20 to 0.34. The cap is active for 74\% of images, so the applied update stays between 0.20 and 0.25 times $r(\mathbf{S})$ on all images. In variants (a) and (d), the ratio exceeds $\rho$ on nearly all images (99.98\% and 99.90\%), and the cap sets their applied update to $\rho\,r(\mathbf{S})$ on almost every image. With the cap in place, adding RM lowers the median ratio from 0.39 in (d) to 0.26.

\noindent \textbf{Spatial allocation of the update.}
Within an image, the update concentrates on fine structure. Figure~\ref{fig:update_map} shows the norm of the capped update at each token, $h_i=\|\mathbf{Z}_i-\mathbf{S}_i\|_2$, which is large on text, thin objects, and boundaries, such as the sign lettering, the crutches, and the fence junctions, and small on smooth regions such as the sky, the flat wall, and open water. Text is also among the details that DuoRAE reconstructs better than RAEv2 in Figure~\ref{fig:rec}.

\section{Conclusion and Future Work}

\noindent \textbf{Conclusion.} We presented DuoRAE, which supplements frozen DINOv3 features with features from a frozen MAE encoder pretrained to reconstruct masked pixels. With the same fusion module, MAE features reduce rFID far more than a second DINOv3 input, but fusing them directly degrades generation. To address this degradation, RCF bounds the MAE-induced update relative to the DINOv3 features and RM aligns the fused latent with their coarse spatial relations, which together lower guided gFID below that of the DINOv3 baseline. Keeping the latent shape and generator of RAEv2, DuoRAE improves reconstruction, guided class-conditional generation, and all three text-to-image benchmarks. 

\noindent \textbf{Future Work.} Future work includes aggregating features from multiple MAE layers, since DuoRAE uses only the final layer, and exploring cross-layer interaction between DINOv3 and MAE, where MAE features are fused into intermediate DINOv3 layers before the K7 aggregation.

{
    \small
    \bibliographystyle{ieeenat_fullname}
    \bibliography{main}
}

\end{document}